\documentclass[letterpaper, 10 pt, conference]{ieeeconf}

\IEEEoverridecommandlockouts
\usepackage{graphicx}
\usepackage{amsmath,amssymb}
\usepackage{booktabs}
\usepackage{multirow}
\usepackage{array}
\usepackage{cite}
\usepackage{xcolor}
\makeatletter
\let\NAT@parse\undefined
\makeatother
\usepackage[hidelinks]{hyperref}

\title{\LARGE \bf
RecoverScope: Physical-State Scoped Skill Recovery for Robot-Use Agents
}

\author{Jiaqi Fan, Xuyu Fan, Rui Xu, Qing Wang, Xu Li, Yili Fu%
}

\begin{document}

\maketitle
\thispagestyle{empty}
\pagestyle{empty}

\begin{abstract}
Vision-language models (VLMs) can control manipulators without demonstrations by grounding objects and invoking motion primitives, yet first-attempt grasps fail frequently due to depth noise, collisions, and occlusion. Fixed retries rarely rescue misaligned grasps, while online VLM repair substantially increases inference latency and token overhead and often causes harmful edits. We propose \textbf{RecoverScope}, a two-stage recovery framework for frozen off-the-shelf VLMs requiring zero target-task demonstrations or fine-tuning. Offline on three development tasks, paired replay runs each candidate skill alongside default retry from matched failure checkpoints, fits a 4D observable physical state scope over effective rescue states, prunes harmful regions, and freezes a compact skill library. Online, a tri-state verifier triggers recovery on confirmed misses or cost-gated unresolved grasps, invoking the highest-ranked matching skill with zero online VLM repair or falling back to default retry when no scope matches. On 10 unseen RoboCasa tasks under Qwen3.8-27B, RecoverScope reduces execution time by 29.6\% and token usage by 50.2\% over online VLM repair while improving success, and more than doubles the success rate of HexaShell at 2.4$\times$ faster execution. Transferred without retraining to Qwen4, the same frozen library reaches 40.0\% success on seven open-top tasks, outperforming fixed retry at 29.3\%, online repair at 35.7\%, and $\pi_{0.5}$ at 35.0\%, while completing 40 of 45 zero-shot trials on a real Franka Panda robot. Code and videos will be available at \url{https://github.com/Jq-F/RecoverScope}.
\end{abstract}

\section{INTRODUCTION}

Vision-language models (VLMs) can drive robot manipulators without task demonstrations by grounding target objects in camera images and invoking general perception and motion primitives~\cite{code_as_policies, voxposer, hexashell}. When an initial grasp succeeds, these open-vocabulary systems transfer cleanly across unseen household tasks and robot embodiments. However, first-attempt grasps fail frequently due to small depth errors, awkward object geometry, rim collisions, and partial occlusion. Even in strong coding-agent harnesses such as HexaShell~\cite{hexashell}, many remaining failures stem from low-level grasp misses and contact slips during physical execution. How a robot responds after a grasp fails, whether it retries blindly, asks the VLM to re-plan from scratch, or invokes a reusable recovery skill, often determines both task success and runtime compute cost.

Existing recovery strategies typically fall into two extremes. Re-executing the same grasp primitive via fixed retry or applying a static heuristic incurs no extra reasoning cost, yet it repeats the same failing approach geometry and rarely rescues misaligned grasps. Conversely, re-prompting the VLM online after every failure to diagnose the error and synthesize a new corrective action roughly doubles token consumption on open-weight backbones, adds tens of seconds per episode, and frequently introduces harmful adjustments that turn recoverable states into terminal failures. While recent robot-use agents such as Fast-RUA~\cite{fastrua} reduce per-turn latency via post-training and HexaShell~\cite{hexashell} accumulates per-task guidance from prior runs, neither answers how a frozen off-the-shelf VLM should reuse recovery skills on unseen tasks. Storing past recoveries in a naive library also falls short: indexing by task name breaks on unseen tasks, admitting skills by single-episode or raw development success rate ignores whether a plain retry would already have succeeded on those same states, and omitting local physical preconditions causes libraries to trigger aggressively on mismatched geometry or occluded and displaced targets.

\begin{figure*}[t]
    \centering
    \includegraphics[width=0.8\textwidth]{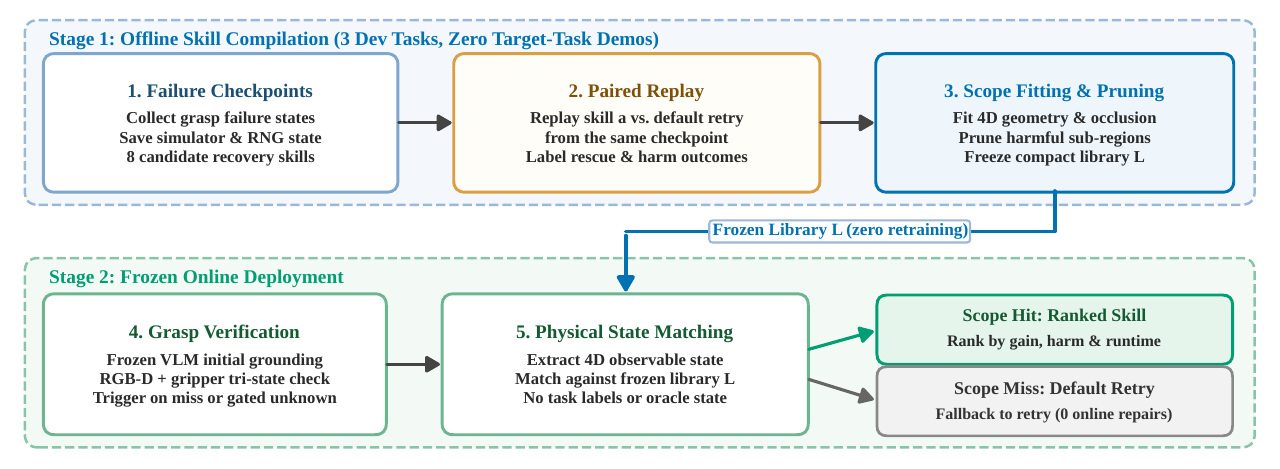}
    \caption{\textbf{Overview of RecoverScope.} \textit{Top:} During offline development on three tasks across 34 failure checkpoints, paired replay executes each candidate skill alongside default retry from the same checkpoint to fit and prune a 4D observable physical state scope before freezing library $\mathcal{L}$. \textit{Bottom:} At deployment time on unseen tasks, new VLM backbones, or a physical robot, RGB-D and proprioceptive verification triggers recovery on confirmed misses or cost-gated unresolved grasps; the agent invokes the highest-ranked matching skill or falls back to default retry with zero online VLM repair.}
    \label{fig:overview}
\end{figure*}

To address this, we propose \textbf{RecoverScope}, a recovery framework for frozen VLMs with zero target-task demonstrations and zero weight fine-tuning, illustrated in Fig.~\ref{fig:overview}. Whether a recovery skill should be invoked depends not on the task label, but on the \emph{observable local physical state} at failure and the skill's \emph{relative recovery gain} over a default retry in that same state. During offline development on three tasks, we run paired replay from failure checkpoints, executing each candidate skill alongside a default retry to identify effective rescues and harmful interventions. From these paired outcomes, we fit an observable applicability scope over 4D local geometry, comprising horizontal span, vertical span, aspect ratio, and forward base distance, together with occlusion and object position checks, prune harmful regions, and freeze the resulting compact library. At deployment time, a lightweight tri-state grasp verifier triggers recovery on confirmed failures or cost-gated unresolved grasps. The agent matches the current physical state against the frozen library and selects a skill by balancing recovery gain, harm rate, and execution time with zero online VLM repair calls, or falls back to default retry when no verified scope covers the state. Because scopes depend only on local physical state, the same frozen library transfers across unseen tasks and VLM backbones without retraining.

We evaluate RecoverScope on unseen RoboCasa kitchen tasks~\cite{robocasa} across Qwen3.8-27B and thinking-enabled Qwen4-35B-A3B, distribution shifts in LIBERO-plus~\cite{libero_plus}, controlled ablations, and a real dual-camera Franka Panda robot. Compiled from three development tasks, our frozen library matches a pretrained $\pi_{0.5}$ baseline~\cite{pi05} while substantially reducing execution time and VLM token cost over online repair, outperforms HexaShell across 100 episodes on the same ten tasks, and transfers without retraining to Qwen4 to outperform all recovery baselines and $\pi_{0.5}$. Under distribution shift on LIBERO-plus, its scope gates fall back conservatively to avoid harmful interventions, and the same frozen pipeline deploys zero-shot on a physical Franka Panda manipulator in Sec.~\ref{sec:realworld}.

Our main contributions are as follows:
\begin{itemize}
    \item We represent recovery preconditions using purely observable 4D local geometry, occlusion, and object position features without privileged simulator state or task labels, enabling a compact frozen library to transfer across unseen tasks and fall back safely under distribution shift.
    \item We evaluate candidate recovery skills against default retry from matched failure checkpoints during development, pruning harmful regions and estimating relative recovery gain, harm rate, and execution cost to support tunable accuracy and budget trade-offs online.
    \item We validate zero-retraining library reuse across Qwen3.8-27B and Qwen4-35B-A3B on unseen RoboCasa tasks, compare directly against $\pi_{0.5}$ and HexaShell, analyze each selection component in controlled ablations, and demonstrate zero-shot deployment on a dual-camera Franka Panda robot.
\end{itemize}

\section{RELATED WORK}

\subsection{Vision-Language-Action Models}
End-to-end vision-language-action (VLA) models train generalist visuomotor policies directly from large-scale robot demonstrations, mapping camera observations and language instructions to continuous actions~\cite{openvla, pi0, pi05, groot}. Models such as $\pi_{0.5}$~\cite{pi05} achieve strong in-distribution performance on manipulation benchmarks including RoboCasa~\cite{robocasa} and LIBERO~\cite{libero}, but require extensive demonstration data and degrade under out-of-distribution layout, viewpoint, or clutter perturbations~\cite{libero_plus}.

\subsection{Robot-Use Agents}
Robot-use agents (RUAs) treat a VLM as a controller that grounds objects in images and invokes perception and motion primitives via code or tool calls. Early approaches such as Code as Policies~\cite{code_as_policies} and VoxPoser~\cite{voxposer} synthesize reactive control programs or closed-loop 3D value maps, while multi-turn agents read execution feedback and visual observations across turns~\cite{rekep, hexashell, fastrua}. HexaShell~\cite{hexashell} uses a task-agnostic Python harness with calibrated camera geometry and optional per-task guidance, whereas Fast-RUA~\cite{fastrua} lowers per-turn latency by post-training open-weight VLMs via supervised fine-tuning and reinforcement learning on RoboCasa and LIBERO trajectories.

\subsection{Failure Detection and Manipulation Recovery}
Detecting grasp failures before transport has been studied through learned failure classifiers, visual-language verifiers, and active perception policies that move cameras to resolve occlusion~\cite{aha, active_perception}. After failure detection, recovery approaches either discover recovery policies in simulation~\cite{recova} or prompt a VLM online to reflect on failures and generate corrective actions~\cite{reflexion, reflect}, which can increase inference latency and token cost in closed-loop execution.

\subsection{Skill Libraries and Paired Evaluation}
Accumulating reusable procedural knowledge from prior trials is widely studied in embodied agents~\cite{voyager, aspire, hexashell}. ASPIRE~\cite{aspire} records verified skills alongside failure context to guide subsequent program generation, while HexaShell~\cite{hexashell} supports optional per-task guidance. RESCUE~\cite{rescue} introduces checkpoint-based paired branching in simulation to evaluate the net value and harm rate of runtime monitors and interventions offline. Building on paired checkpoint evaluation, we compile paired outcomes against default retry directly into numerical 4D physical state scopes and a frozen selector that executes verified skills without online VLM repair.

\section{METHOD}

We formulate failure recovery for frozen VLM manipulation agents in two stages: offline skill compilation on a small set of development tasks, followed by online retrieval from the frozen library on unseen tasks, VLM backbones, and a physical manipulator. Throughout both stages, the VLM weights remain frozen and online execution relies solely on calibrated RGB-D observations, robot proprioception, and the task instruction.

\subsection{Problem Formulation}

Given a language instruction $I$ and calibrated multi-view RGB-D cameras, a frozen VLM first predicts normalized 2D bounding boxes for the target object and placement destination. Camera intrinsics and extrinsics unproject the foreground depth cluster inside each box into 3D world coordinates, which are passed to general motion primitives covering pre-grasp approach, gripper closure, lift, transport, and placement.

\subsubsection{Sensor Observations}
Online perception, grasp verification, and skill selection consume only sensor observations
\begin{equation}
\mathcal{O}_t = \big(\{\mathrm{RGB}_v, \mathrm{Depth}_v, K_v, T^{\mathrm{world}}_v\}_{v \in \mathcal{V}},\; q_t,\; I\big),
\end{equation}
where $q_t$ denotes robot proprioception including end-effector pose, base pose, and gripper width. Privileged simulator ground truth such as object body IDs or contact flags is never exposed to the online agent, and task success is evaluated post-episode.

\subsubsection{Grasp Verification}
After every grasp and lift primitive, a lightweight verifier outputs a tri-state holding verdict $v_t \in \{\textsc{Holding}, \textsc{NotHolding}, \textsc{Unknown}\}$ by fusing wrist and third-person RGB-D foreground occupancy, object co-motion with the end-effector, and gripper width. Confirmed misses ($v_t = \textsc{NotHolding}$) enter the recovery loop directly, while unresolved observations ($v_t = \textsc{Unknown}$), typically under partial occlusion, are handled by an empirical value-of-information rule that selects among active camera observation, proceeding, and regrasping.

\subsection{Physical State Representation}

When a grasp failure is routed to recovery, the agent summarizes the failure context into a task-agnostic, observable physical feature vector:
\begin{equation}
\phi(s) = \big(\mathbf{g}(s),\; o_{\mathrm{occ}}(s),\; o_{\mathrm{orig}}(s),\; o_{\mathrm{empty}}(s)\big),
\end{equation}
where:
\begin{itemize}
    \item $\mathbf{g}(s) = (g_{\mathrm{ext}}, g_z, g_{\mathrm{ar}}, g_{\mathrm{dist}}) \in \mathbb{R}^4$ is a 4D vector of transferable local geometry computed directly from the unprojected target depth cluster: maximum horizontal span $g_{\mathrm{ext}}$, visible vertical span $g_z$ between the 90th and 10th depth percentiles, horizontal aspect ratio $g_{\mathrm{ar}}$, and forward distance from the robot base in the base frame $g_{\mathrm{dist}}$. Excluding scene-specific absolute coordinates such as raw world $z$ or pixel count allows the features to transfer across tables, counters, and robots.
    \item $o_{\mathrm{occ}}(s) \in \{\emph{clear}, \emph{partial}, \emph{occluded}\}$ indicates the visibility of the target region in the primary view.
    \item $o_{\mathrm{orig}}(s) \in \{\emph{present}, \emph{displaced}\}$ measures whether the foreground depth cluster remains at the original target location or has shifted after the failed grasp, and $o_{\mathrm{empty}}(s) \in \{0, 1\}$ records whether the gripper is empty after lift.
\end{itemize}
Because $\phi(s)$ contains neither task names nor object category labels, skills indexed by $\phi(s)$ can be retrieved on unseen tasks whenever similar local grasp geometry and failure conditions recur.

\subsection{Offline Skill Evaluation and Scope Construction}

We generate eight candidate recovery skills $\mathcal{A}_{\mathrm{cand}} = \{a_1, \dots, a_8\}$ from grasp failures observed on three development tasks. Each candidate is a short, parameterized Python recovery skill synthesized by the frozen VLM on development failures, combining primitives such as wrist-camera recentering, rim-offset shifts, yaw rotation, minor-axis PCA alignment, base stepping, or alternate-view relocalization.

To evaluate whether a candidate skill $a \in \mathcal{A}_{\mathrm{cand}}$ improves upon a plain default retry $a_0$, we capture $N_{\mathrm{dev}}=34$ failure checkpoints $\{c_1, \dots, c_{N_{\mathrm{dev}}}\}$ across the development tasks. For every checkpoint $c_i$, we save the full simulator and RNG state and perform paired replay: from the restored checkpoint $c_i$, we execute both the default retry $a_0$ and each candidate skill $a \in \mathcal{A}_{\mathrm{cand}}$ to episode completion, recording binary episode outcomes $y(c_i, a), y(c_i, a_0) \in \{0, 1\}$ and extra recovery execution times $\tau(c_i, a)$.

Each paired trial $(c_i, a)$ defines two binary indicators identifying effective rescue states $\mathcal{D}^+_a$ and harmful states $\mathcal{D}^-_a$, while tied outcomes remain in the evaluation denominator:
\begin{align}
\mathbb{I}_{\mathrm{rescue}}(c_i, a) &= \mathbb{I}\!\left[y(c_i, a)=1 \land y(c_i, a_0)=0\right], \\
\mathbb{I}_{\mathrm{harm}}(c_i, a) &= \mathbb{I}\!\left[y(c_i, a)=0 \land y(c_i, a_0)=1\right],
\end{align}
with $\mathcal{D}^+_a = \{c_i : \mathbb{I}_{\mathrm{rescue}}(c_i, a) = 1\}$ and $\mathcal{D}^-_a = \{c_i : \mathbb{I}_{\mathrm{harm}}(c_i, a) = 1\}$.

\subsubsection{Scope Fitting and Pruning}
Rather than admitting a skill globally or fitting a wide bounding box over all successful trials, we construct a physical applicability scope $\mathcal{S}_a$ for each candidate $a$ in two steps:
\begin{enumerate}
    \item \emph{Initial scope fitting:} Over the rescue checkpoints in $\mathcal{D}^+_a$, we fit an axis-aligned 4D hyper-rectangle over $\mathbf{g}(c_i)$ expanded by fixed per-dimension additive margins $m_j$ ($0.045$\,m for $g_{\mathrm{ext}}$ and $g_z$, $0.50$ for $g_{\mathrm{ar}}$, and $0.16$\,m for $g_{\mathrm{dist}}$), giving $[\min_{c_i \in \mathcal{D}^+_a} g_j(c_i) - m_j,\; \max_{c_i \in \mathcal{D}^+_a} g_j(c_i) + m_j]$ along each dimension, intersected with the observed discrete states $(o_{\mathrm{occ}}, o_{\mathrm{orig}}, o_{\mathrm{empty}})$.
    \item \emph{Harmful region pruning:} For any harmful checkpoint $c_j \in \mathcal{D}^-_a$ falling inside this initial scope, if a single geometric dimension cleanly separates $c_j$ from all points in $\mathcal{D}^+_a$, we set that dimension's bound to the midpoint between the nearest rescue boundary in $\mathcal{D}^+_a$ and $c_j$, excluding $c_j$ while preserving $\mathcal{D}^+_a$. Any inseparable interior harmful checkpoint remains inside $\mathcal{S}_a$ and is bounded by the empirical harm-rate threshold below, yielding the pruned scope $\mathcal{S}_a$.
\end{enumerate}

\subsubsection{Skill Admission}
We evaluate each candidate $a$ on the development checkpoints covered by its pruned scope, $\mathcal{C}(\mathcal{S}_a) = \{c_i : \phi(c_i) \in \mathcal{S}_a\}$:
\begin{align}
\Delta P(a \mid \mathcal{S}_a) &= \frac{1}{|\mathcal{C}(\mathcal{S}_a)|} \sum_{c_i \in \mathcal{C}(\mathcal{S}_a)} \big(y(c_i, a) - y(c_i, a_0)\big), \\
R_{\mathrm{harm}}(a \mid \mathcal{S}_a) &= \frac{1}{|\mathcal{C}(\mathcal{S}_a)|} \sum_{c_i \in \mathcal{C}(\mathcal{S}_a)} \mathbb{I}_{\mathrm{harm}}(c_i, a).
\end{align}
Because each skill $a$ is evaluated on its own scope $\mathcal{C}(\mathcal{S}_a)$, the baseline retry success rate varies across skills; ranking by relative gain $\Delta P(a \mid \mathcal{S}_a)$ is therefore distinct from ranking by raw success rate. A skill $a$ is admitted into the verified library $\mathcal{L}$ if it meets four thresholds:
\begin{equation}
\begin{aligned}
|\mathcal{C}(\mathcal{S}_a)| &\ge 2, &
|\mathcal{D}^+_a \cap \mathcal{C}(\mathcal{S}_a)| &\ge 2, \\
\Delta P(a \mid \mathcal{S}_a) &\ge 0.15, &
R_{\mathrm{harm}}(a \mid \mathcal{S}_a) &\le 0.10.
\end{aligned}
\end{equation}
Each admitted entry stores its executable code, pruned scope $\mathcal{S}_a$, relative recovery gain $\Delta P(a \mid \mathcal{S}_a)$, harm rate $R_{\mathrm{harm}}(a \mid \mathcal{S}_a)$, and mean extra execution time $\bar{\tau}_a$. Once compiled, $\mathcal{L}$ is frozen and never modified during held-out testing.

\subsection{Online Skill Retrieval and Selection}

At test time, whenever the verifier routes a failed grasp to recovery within the per-stage attempt budget $K_{\max}=3$, the agent extracts $\phi(s_t)$ and retrieves matching frozen skills not yet tried in the current stage:
\begin{equation}
\mathcal{M}(s_t) = \{a \in \mathcal{L} : \phi(s_t) \in \mathcal{S}_a,\; a \notin \mathcal{H}_{\mathrm{tried}}\},
\end{equation}
where $\mathcal{H}_{\mathrm{tried}}$ denotes the set of recovery skills already executed during the current episode.
\begin{itemize}
    \item \textbf{Fallback to default retry:} When $\mathcal{M}(s_t) = \emptyset$, either because no verified scope covers the state or because all matching skills have been tried or filtered out, the agent skips library intervention and falls back to the default retry $a_0$, making zero online VLM repair calls. Under out-of-distribution geometry or lighting shift, this gate prevents mismatched skills from corrupting recoverable states.
    \item \textbf{Skill ranking:} When $\mathcal{M}(s_t) \neq \emptyset$, the agent ranks candidates lexicographically by highest relative gain $\Delta P(a \mid \mathcal{S}_a)$, breaking ties by lower harm rate $R_{\mathrm{harm}}(a \mid \mathcal{S}_a)$ and lower mean execution time $\bar{\tau}_a$. To support accuracy-budget trade-offs without recompiling the library, our retrieval rule exposes two runtime knobs: a \emph{cost-tiebreak tolerance} $\epsilon_{\mathrm{cost}}$ that selects the lowest-harm, fastest skill within $\epsilon_{\mathrm{cost}}$ of the top gain, and a \emph{strict zero-harm} filter requiring $R_{\mathrm{harm}}(a \mid \mathcal{S}_a) = 0$, which excludes admitted skills with residual interior harm ($0 < R_{\mathrm{harm}} \le 0.10$).
\end{itemize}
After executing either the selected skill or fallback retry, the agent re-verifies the grasp and repeats up to $K_{\max}$ attempts before proceeding to transport and placement once $v_t = \textsc{Holding}$.

\section{EXPERIMENTS}

We evaluate RecoverScope on unseen household manipulation tasks in RoboCasa~\cite{robocasa}, distribution shifts in LIBERO-plus~\cite{libero_plus}, controlled ablations across two VLM backbones, and a physical dual-camera Franka Panda robot.

\subsection{Experimental Setup}

\subsubsection{Benchmarks and Splits}
On \emph{RoboCasa}~\cite{robocasa}, offline library compilation uses 3 development tasks, yielding 34 failure checkpoints and 306 paired branches across 8 candidate skills. Once compiled, every library is frozen and evaluated on 10 unseen held-out tasks with 20 paired seeds per task, totaling 1,200 natural episodes across six methods. Seven of these tasks are open-top pick-and-place tasks suited to top-down grasping, while three involve cabinet overhangs or flat blades; we report both the full 10-task set and the 7-task open-top subset. On \emph{LIBERO-plus}~\cite{libero_plus} with a Franka Panda arm, we evaluate 12 out-of-distribution perturbation tasks spanning table, view, language, clutter, layout, and lighting shifts over 5 seeds per task, using target-robot libraries compiled on 3 disjoint development tasks.

\subsubsection{Backbones and Baselines}
We evaluate two frozen open-weight VLM backbones without fine-tuning: non-thinking Qwen3.8-27B and thinking-enabled Qwen4-35B-A3B at low reasoning effort. Qwen4 directly reuses the frozen RoboCasa library compiled under Qwen3.8 without recompilation. All six recovery methods share the same perception, motion primitives, and upstream handoff verifier: Fixed Retry, Task-Indexed, Single-Success with an unpruned 2D scope, SR-Filtered with a raw development success rate threshold of 0.15 and 2D scope, Online Repair querying the VLM after every confirmed failure, and Ours. We also benchmark official demonstration-pretrained $\pi_{0.5}$~\cite{pi05} using the human300 checkpoint, which includes 9 of the 10 test tasks in pretraining, and HexaShell with Qwen3.8-27B~\cite{hexashell} without task-specific skills.

\subsubsection{Evaluation Metrics}
We report task success rate \textbf{SR} in percent, average episode execution time \textbf{Time} in seconds, average VLM queries per episode \textbf{VLM Calls}, and average VLM token consumption \textbf{Tokens}. On Qwen4, all methods on the same seed share the initial VLM grounding step while executing all subsequent relocalization and recovery calls live, and reported times and tokens include the full initial grounding cost.

\subsection{Main Results on RoboCasa}

\begin{table*}[t]
\centering
\caption{Main Results on Unseen RoboCasa Tasks across 20 Paired Seeds per Task. Highest success rate in each block is in \textbf{bold}.}
\label{tab:robocasa_main}
\setlength{\tabcolsep}{10pt}
\begin{tabular}{llrrrr}
\toprule
Backbone / Split & Method & SR (\%) & Time (s) & VLM Calls & Tokens \\
\midrule
\multirow{7}{*}{\shortstack[l]{Qwen3.8-27B\\10 unseen tasks}}
 & Fixed Retry & 22.0 & 72.1 & 1.40 & 752 \\
 & Task-Indexed & 20.5 & 70.3 & 1.40 & 755 \\
 & Single-Success & 21.5 & 76.2 & 1.60 & 865 \\
 & SR-Filtered & \textbf{27.0} & 97.6 & 2.48 & 1,350 \\
 & Online Repair & 25.0 & 128.8 & 3.14 & 2,326 \\
 & \textbf{Ours} & 26.5 & 90.7 & 2.13 & 1,158 \\
 & $\pi_{0.5}$ & 26.5 & 98.8 & --- & --- \\
\midrule
\multirow{8}{*}{\shortstack[l]{Qwen4-35B-A3B\\7 open-top tasks\\frozen Q3.8 lib}}
 & Fixed Retry & 29.3 & 143.9 & 1.39 & 1,394 \\
 & Task-Indexed & 30.7 & 146.6 & 1.38 & 1,402 \\
 & Single-Success & 31.4 & 162.6 & 1.58 & 1,600 \\
 & SR-Filtered & 37.9 & 238.1 & 2.25 & 2,395 \\
 & Online Repair & 35.7 & 270.7 & 2.94 & 3,346 \\
 & \textbf{Ours} & \textbf{40.0} & 211.5 & 1.97 & 2,008 \\
 & \textit{Qwen3.8 Ours} & 37.9 & 89.7 & 2.11 & 1,148 \\
 & $\pi_{0.5}$ & 35.0 & 99.9 & --- & --- \\
\bottomrule
\end{tabular}
\end{table*}

\begin{figure}[t]
    \centering
    \includegraphics[width=0.8\columnwidth]{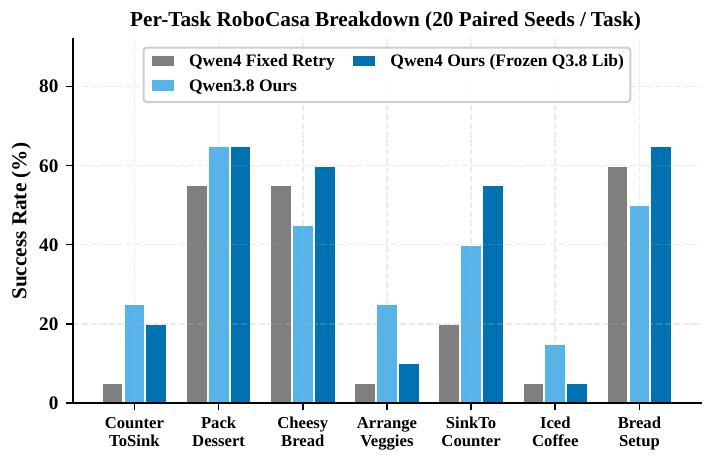}
    \caption{\textbf{Per-task breakdown on the 7 open-top RoboCasa tasks across 20 paired seeds per task.} Reusing the frozen Qwen3.8 library on Qwen4-35B-A3B improves over fixed retry on six of seven tasks and ties on Iced Coffee, with the largest gains on PickPlaceSinkToCounter at 55\% vs.\ 20\% and PickPlaceCounterToSink at 20\% vs.\ 5\%.}
    \label{fig:robocasa_pertask}
\end{figure}

Table~\ref{tab:robocasa_main} summarizes RoboCasa results across both VLM backbones. Under Qwen3.8-27B on all 10 unseen tasks, our frozen library reaches 26.5\% success, matching the demonstration-pretrained $\pi_{0.5}$ baseline and outperforming a task-indexed library at 20.5\%. Compared to Online Repair at 25.0\%, our method achieves higher success while reducing average execution time by 29.6\% across all 10 tasks and cutting VLM token consumption by 50.2\% with zero online repair queries. On the 39 paired episodes where both methods succeed, our framework still runs 17.8\% faster, at 74.2s versus 90.3s. On the 7 open-top tasks, our method reaches 37.9\%, ahead of Fixed Retry at 31.4\%, Online Repair at 35.7\%, and $\pi_{0.5}$ at 35.0\%, while matching SR-Filtered with 14.9\% fewer tokens.

When transferred zero-shot to thinking-enabled Qwen4-35B-A3B without recompiling the Qwen3.8 library, shown in Table~\ref{tab:robocasa_main} and Fig.~\ref{fig:robocasa_pertask}, our method reaches 40.0\% success. This significantly outperforms Fixed Retry at 29.3\% with 19 wins versus 4 losses ($p=0.0026$ under an exact paired McNemar test), Task-Indexed at 30.7\%, and Single-Success at 31.4\%, while also outperforming Online Repair at 35.7\% with 40.0\% fewer tokens, SR-Filtered at 37.9\% with 16.2\% fewer tokens, and $\pi_{0.5}$ at 35.0\%. On paired thinking-mode checks over 5-seed RoboCasa and 3-seed LIBERO-plus subsets, enabling low-effort thinking lifts Qwen4 Ours from 25.7\% to 31.4\% on RoboCasa and from 19.4\% to 30.6\% on LIBERO-plus.

\subsubsection{Comparison with HexaShell}
To directly compare against an external coding-based robot-use agent under the same frozen Qwen3.8-27B backbone, Table~\ref{tab:hexashell} reports 100 episodes per method on the same 10 unseen RoboCasa tasks across seeds 1 to 10 without task-specific skills. Our frozen library achieves 30.0\% overall success and 42.9\% on the 7 open-top tasks, outperforming HexaShell at 14.0\% overall and 20.0\% on the 7 open-top tasks, while running 2.4$\times$ faster at 92.2s versus 218.6s and cutting average VLM turns from 20.78 to 2.14. Because HexaShell re-sends multi-turn code and image history across an average of 20.8 turns, its per-episode token usage reaches 284.8k compared to 1.16k for our system. In an additional 30-episode check across seeds 1 to 3, supplying our recovery library purely as natural-language prompts to HexaShell yielded 13.3\% compared to 16.7\% without prompts, indicating that text-only prompting did not improve performance under this open-weight backbone.

\begin{table}[t]
\centering
\footnotesize
\caption{Comparison with HexaShell and $\pi_{0.5}$ on 10 Unseen RoboCasa Tasks across Seeds 1 to 10, Averaged over 100 Episodes per Method under Qwen3.8-27B. Highest success rate in each column is in \textbf{bold}.}
\label{tab:hexashell}
\setlength{\tabcolsep}{3.5pt}
\begin{tabular}{lrrrrr}
\toprule
Method & 10-Task SR & 7-Task SR & Time (s) & Calls & Tokens \\
\midrule
HexaShell & 14.0 & 20.0 & 218.6 & 20.78 & 284.8k \\
Fixed Retry & 20.0 & 28.6 & 73.3 & 1.39 & 0.75k \\
Online Repair & 22.0 & 31.4 & 131.4 & 3.20 & 2.39k \\
$\pi_{0.5}$ & 27.0 & 32.9 & 98.5 & --- & --- \\
\textbf{Ours} & \textbf{30.0} & \textbf{42.9} & 92.2 & 2.14 & 1.16k \\
\bottomrule
\end{tabular}
\end{table}

\subsection{Robustness under Distribution Shift on LIBERO-plus}

\begin{table}[t]
\centering
\caption{Distribution Shift Perturbations on LIBERO-plus across 12 Tasks and 60 Episodes per Method using Target-Robot Frozen Libraries. Rec.\ Actions counts total library hits or online repairs; all methods incur 0 empty transports.}
\label{tab:libero}
\setlength{\tabcolsep}{4pt}
\begin{tabular}{lrrrr}
\toprule
Method & SR (\%) & Time (s) & Tokens & Rec.\ Actions \\
\midrule
\multicolumn{5}{l}{\textit{Qwen3.8-27B}} \\
Fixed Retry & \textbf{40.0} & 36.5 & 538 & 0 \\
SR-Filtered & 35.0 & 36.0 & 539 & 31 \\
Online Repair & 36.7 & 80.7 & 1,493 & 44 \\
\textbf{Ours} & 38.3 & 41.3 & 539 & 8 \\
\midrule
\multicolumn{5}{l}{\textit{Qwen4-35B-A3B}} \\
Fixed Retry & \textbf{33.3} & 88.7 & 993 & 0 \\
Single-Success & 26.7 & 88.8 & 993 & 6 \\
SR-Filtered & 21.7 & 88.9 & 993 & 14 \\
Online Repair & 16.7 & 134.6 & 1,756 & 24 \\
\textbf{Ours} & \textbf{33.3} & 90.5 & 993 & 0 \\
\bottomrule
\end{tabular}
\end{table}

\begin{figure}[t]
    \centering
    \includegraphics[width=0.8\columnwidth]{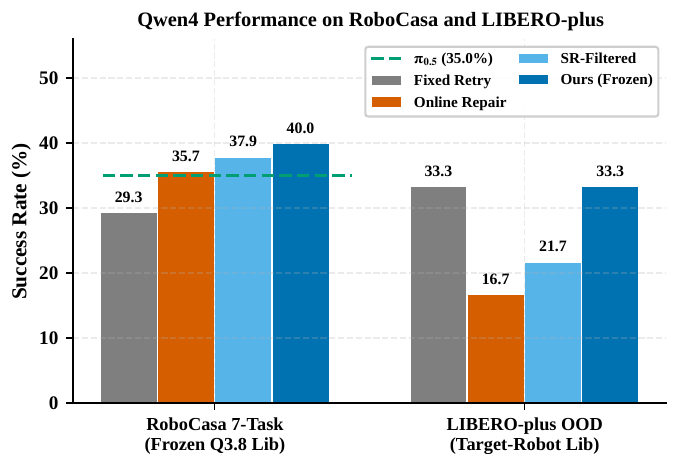}
    \caption{\textbf{Qwen4 performance on RoboCasa and LIBERO-plus.} On RoboCasa, reusing the frozen Qwen3.8 library outperforms all baselines and $\pi_{0.5}$. On LIBERO-plus under severe distribution shift, our scope gate falls back conservatively across all 26 confirmed failures and preserves 33.3\% success, whereas unpruned libraries and online repair drop sharply.}
    \label{fig:qwen4_transfer}
\end{figure}

Table~\ref{tab:libero} and Fig.~\ref{fig:qwen4_transfer} evaluate robustness under severe visual and geometric perturbations on 12 LIBERO-plus Franka Panda tasks. Under Qwen3.8-27B, our method achieves 38.3\% success, outperforming SR-Filtered at 35.0\% and Online Repair at 36.7\% while running nearly $2\times$ faster than online repair with 64\% fewer tokens. Direct transfer of the RoboCasa library without target-robot compilation achieves 36.7\%, matching online repair. Under Qwen4-35B-A3B, this benchmark tests whether scope gating avoids negative transfer when perturbations push failure states outside the verified domain: across 26 confirmed grasp failures, our method abstains from mismatched library interventions and preserves 33.3\% success, including 63.3\% on LIBERO-Spatial. In contrast, SR-Filtered fires 14 out-of-distribution skills and drops to 21.7\%, with 8 wins versus 1 loss for Ours ($p=0.039$), while Online Repair executes 24 online edits and falls to 16.7\%, with 10 wins versus 0 losses for Ours ($p=0.0020$).

\subsection{Ablation Study}

\begin{table}[t]
\centering
\footnotesize
\caption{Controlled-Variable Ablation with Identical 4D Geometry, Additive Margins, and Discrete Physical Gates across 840 Episodes in an Independent Run.}
\label{tab:ablation}
\setlength{\tabcolsep}{3.5pt}
\begin{tabular}{lrrrr}
\toprule
Variant & SR (\%) & Time (s) & Calls & Tokens \\
\midrule
\multicolumn{5}{l}{\textit{Qwen3.8-27B, 7 Open-Top Tasks}} \\
A: 4D Scope, Raw SR & \textbf{35.0} & 87.0 & 2.30 & 1,257 \\
B: Paired-Replay Gain & 30.0 & 60.5 & 2.32 & 1,268 \\
C: B + Harm Pruning & 29.3 & \textbf{58.5} & 2.14 & 1,166 \\
\textbf{D: C + Cost Ranking} & 31.4 & 60.5 & \textbf{2.13} & \textbf{1,162} \\
\midrule
\multicolumn{5}{l}{\textit{Qwen4-35B-A3B, 7 Open-Top Tasks}} \\
A: 4D Scope, Raw SR & \textbf{37.1} & 228.7 & 2.09 & 2,130 \\
B: Paired-Replay Gain & 34.3 & 219.6 & 2.17 & 2,186 \\
C: B + Harm Pruning & 30.0 & 221.4 & 1.99 & 2,133 \\
\textbf{D: C + Cost Ranking} & 28.6 & \textbf{212.6} & \textbf{1.97} & \textbf{2,065} \\
\bottomrule
\end{tabular}
\end{table}

\begin{figure*}[t]
    \centering
    \includegraphics[width=0.8\textwidth]{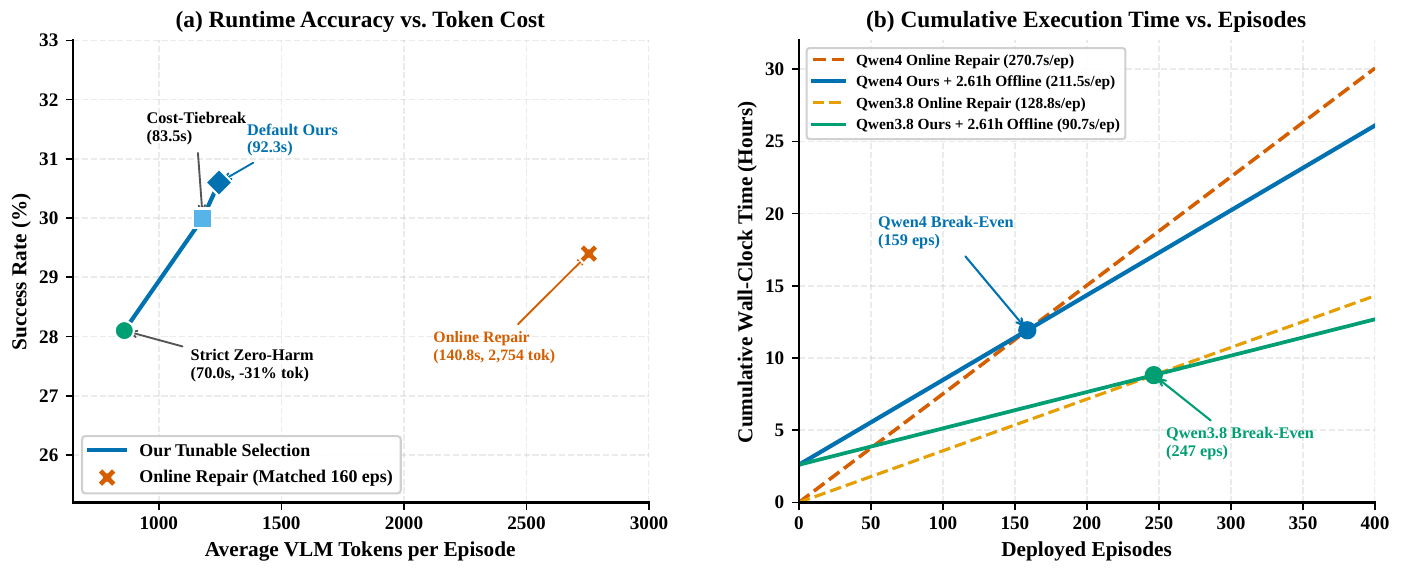}
    \caption{\textbf{Runtime trade-off and offline break-even analysis.} \textit{(a)} Tuning only runtime selection on the frozen library across 160 paired RoboCasa episodes spanning natural and position-drift scenes under Qwen3.8-27B shows a clear accuracy-budget trade-off against the matched 160-episode Online Repair baseline (29.4\%, 140.8s, 2,754 tokens). \textit{(b)} Estimated cumulative execution time including the 2.61-hour offline branch simulation cost breaks even against main-table Online Repair after 159 episodes on Qwen4 and 247 episodes on Qwen3.8.}
    \label{fig:pareto}
\end{figure*}

In Table~\ref{tab:robocasa_main}, SR-Filtered uses an unpruned 2D scope whereas Ours combines 4D scoping, paired-replay admission, harm pruning, and cost-risk ranking. To isolate these selection rules under identical inputs, we compile four controlled 4D variants from the same 8 candidates and 34 checkpoints while holding the 4D geometric features, per-dimension additive margins $m_j$, and discrete physical gates fixed. Table~\ref{tab:ablation} evaluates this controlled suite in an independent paired run on the 7 open-top tasks over 140 episodes per variant on Qwen3.8 and 70 episodes per variant on Qwen4, totaling 840 episodes, using shared initial grounding across Variants A to D to isolate recovery selection variance from Table~\ref{tab:robocasa_main}. Table~\ref{tab:ablation} shows two main patterns across the four 4D variants. First, \emph{4D physical state scoping drives raw cross-task success}: equipping raw success-rate admission with our 4D physical state scope in Variant A yields the highest raw success rate on both backbones, reaching 35.0\% on Qwen3.8 and 37.1\% on Qwen4. Second, \emph{harm pruning reduces VLM calls and token usage}: adding harm pruning from B to C lowers VLM calls by 0.18 and cuts 53 to 102 tokens on both backbones, achieving the lowest VLM call and token counts in Variants C and D (2.13 calls and 1,162 tokens on Qwen3.8; 1.97 calls and 2,065 tokens on Qwen4). Because all seven admitted skills have distinct development gains, default zero-tolerance tie-breaking produces identical selection rules for C and D; the explicit effect of cost-aware ranking is evaluated in Fig.~\ref{fig:pareto} with a 0.05 gain tolerance. Inspecting the compiled libraries shows that pruning narrows the fast wrist-recenter skill from 14 to 10 development checkpoints, lifting its estimated gain from 0.21 to 0.40 and ranking it above slower multi-view relocalization skills; under a 34-checkpoint development pool, pruning therefore trades a few points of raw accuracy for lower VLM call and token overhead.

\subsection{Efficiency and Verification Analysis}

\subsubsection{Runtime Trade-Off and Offline Cost}
Across 160 paired RoboCasa episodes on four tasks, comprising 80 natural episodes and 80 episodes with 3.5\,cm object-position drift under Qwen3.8-27B, our default frozen library reaches 30.6\% success in 92.3s and 1,245 tokens compared to 29.4\% in 140.8s and 2,754 tokens for matched Online Repair, saving 34.4\% execution time and 54.8\% tokens. Adjusting only the runtime selection rule on the same frozen library yields a tunable accuracy-budget trade-off in Fig.~\ref{fig:pareto}: enabling cost-tiebreak with a 0.05 tolerance reduces execution time to 83.5s (40.7\% faster than Online Repair) and tokens to 1,179 (57.2\% fewer) at 30.0\% success, while strict zero-harm filtering reduces execution time to 70.0s and tokens to 859 at 28.1\% success. Accounting for the 2.61-hour one-time offline simulation cost of all 306 development branches, estimated cumulative runtime breaks even against Online Repair after 159 episodes on Qwen4-35B-A3B and 247 episodes on Qwen3.8-27B.

\subsubsection{Grasp Verification}
Under controlled occlusion across 18 episodes, value-of-information gated tri-state verification reaches 5/18 success compared to 0/18 for both binary and fixed dual-view checking, while matching fixed dual-view checking on natural scenes at 3/18 without unnecessary camera motion.

\subsection{Real-World Validation on Franka Panda}
\label{sec:realworld}

To verify that our sensor-only physical-state pipeline transfers beyond simulation, we deploy the frozen recovery pipeline with a calibrated third-person camera and wrist-mounted RGB-D camera on a physical Franka Panda manipulator. All three physical tasks are evaluated strictly zero-shot, requiring only standard hand-eye calibration with no real-world demonstrations or model fine-tuning. As shown in Table~\ref{tab:realworld}, the system achieves 14/15 or 93.3\% on picking a blue block into a box, 13/15 or 86.7\% on grasping a target object amid visual distractors, and 13/15 or 86.7\% on block stacking, reaching an overall zero-shot success rate of 88.9\% across 45 trials.

\begin{table}[t]
\centering
\caption{Zero-Shot Real-World Validation on a Dual-Camera Franka Panda with Hand-Eye Calibration Only.}
\label{tab:realworld}
\setlength{\tabcolsep}{6pt}
\begin{tabular}{llrr}
\toprule
Task & Description & Success & SR (\%) \\
\midrule
Task 1 & Pick blue block into box & 14/15 & 93.3 \\
Task 2 & Grasp target object under clutter & 13/15 & 86.7 \\
Task 3 & Block stacking & 13/15 & 86.7 \\
\midrule
\textbf{Overall} & \textbf{All three zero-shot tasks} & \textbf{40/45} & \textbf{88.9} \\
\bottomrule
\end{tabular}
\end{table}

\section{CONCLUSION}

We presented \textbf{RecoverScope}, a recovery framework that enables frozen VLM manipulation agents to decide when and which reusable recovery skill to invoke without target-task demonstrations or weight fine-tuning. Compiled once from three development tasks and frozen thereafter, our compact library matches $\pi_{0.5}$ on unseen RoboCasa tasks while reducing execution time by 29.6\% and token cost by 50.2\% over online VLM repair, outperforms HexaShell across 100 episodes on the same ten tasks, transfers without retraining to Qwen4-35B-A3B to reach 40.0\% success, avoids harmful interventions under distribution shift on LIBERO-plus, and deploys zero-shot on a physical Franka Panda with 40 of 45 successful trials. By separating reusable physical recovery from expensive online replanning, this work offers a practical scheme for deploying reliable and compute-efficient robot-use agents in real-world manipulation.

\bibliographystyle{IEEEtran}
\bibliography{reference}

@inproceedings{code_as_policies,
  title={Code as Policies: Language Model Programs for Embodied Control},
  author={Liang, Jacky and Huang, Wenlong and Xia, Fei and Xu, Peng and Hausman, Karol and Ichter, Brian and Florence, Pete and Zeng, Andy},
  booktitle={IEEE International Conference on Robotics and Automation (ICRA)},
  pages={9493--9500},
  year={2023}
}

@inproceedings{voxposer,
  title={VoxPoser: Composable 3D Value Maps for Robotic Manipulation with Language Models},
  author={Huang, Wenlong and Wang, Chen and Zhang, Ruohan and Li, Yunzhu and Wu, Jiajun and Fei-Fei, Li},
  booktitle={Proceedings of the 7th Conference on Robot Learning (CoRL)},
  volume={229},
  pages={540--562},
  year={2023}
}

@inproceedings{rekep,
  title={ReKep: Spatio-Temporal Reasoning of Relational Keypoint Constraints for Robotic Manipulation},
  author={Huang, Wenlong and Wang, Chen and Li, Yunzhu and Zhang, Ruohan and Fei-Fei, Li},
  booktitle={Proceedings of the 8th Conference on Robot Learning (CoRL)},
  volume={270},
  pages={4573--4602},
  year={2024}
}

@inproceedings{openvla,
  title={OpenVLA: An Open-Source Vision-Language-Action Model},
  author={Kim, Moo Jin and Pertsch, Karl and Karamcheti, Siddharth and Xiao, Ted and Balakrishna, Ashwin and Nair, Suraj and Rafailov, Rafael and Foster, Ethan P. and Sanketi, Pannag R. and Vuong, Quan and others},
  booktitle={Proceedings of the 8th Conference on Robot Learning (CoRL)},
  volume={270},
  pages={2679--2713},
  year={2024}
}

@article{pi0,
  title={$\pi_0$: A Vision-Language-Action Flow Model for General Robot Control},
  author={Black, Kevin and Brown, Noah and Driess, Danny and Esmail, Adnan and Equi, Michael and Finn, Chelsea and Fusai, Niccolo and Groom, Lachy and Hausman, Karol and Ichter, Brian and others},
  journal={arXiv preprint arXiv:2410.24164},
  year={2024}
}

@inproceedings{pi05,
  title={$\pi_{0.5}$: A Vision-Language-Action Model with Open-World Generalization},
  author={Black, Kevin and Brown, Noah and Darpinian, James and Dhabalia, Karan and Driess, Danny and Esmail, Adnan and Equi, Michael Robert and Finn, Chelsea and Fusai, Niccolo and Galliker, Manuel Y. and others},
  booktitle={Proceedings of the 9th Conference on Robot Learning (CoRL)},
  volume={305},
  pages={17--40},
  year={2025}
}

@article{groot,
  title={GR00T N1: An Open Foundation Model for Generalist Humanoid Robots},
  author={Bjorck, Johan and Casta{\~n}eda, Fernando and Cherniadev, Nikita and Da, Xingye and Ding, Runyu and Fan, Linxi and Fang, Yu and Fox, Dieter and Hu, Fengyuan and Huang, Spencer and others},
  journal={arXiv preprint arXiv:2503.14734},
  year={2025}
}

@inproceedings{robocasa,
  title={RoboCasa: Large-Scale Simulation of Everyday Tasks for Generalist Robots},
  author={Nasiriany, Soroush and Maddukuri, Abhiram and Zhang, Lance and Parikh, Adeet and Lo, Aaron and Joshi, Abhishek and Mandlekar, Ajay and Zhu, Yuke},
  booktitle={Robotics: Science and Systems (RSS)},
  year={2024}
}

@inproceedings{libero,
  title={LIBERO: Benchmarking Knowledge Transfer for Lifelong Robot Learning},
  author={Liu, Bo and Zhu, Yifeng and Gao, Chongkai and Feng, Yihao and Liu, Qiang and Zhu, Yuke and Stone, Peter},
  booktitle={Advances in Neural Information Processing Systems (NeurIPS)},
  volume={36},
  pages={44776--44791},
  year={2023}
}

@article{libero_plus,
  title={LIBERO-Plus: In-depth Robustness Analysis of Vision-Language-Action Models},
  author={Fei, Senyu and Wang, Siyin and Shi, Junhao and Dai, Zihao and Cai, Jikun and Qian, Pengfang and Ji, Li and He, Xinzhe and Zhang, Shiduo and Fei, Zhaoye and Fu, Jinlan and Gong, Jingjing and Qiu, Xipeng},
  journal={arXiv preprint arXiv:2510.13626},
  year={2025}
}

@article{hexashell,
  title={HexaShell: A Universal Harness for Robot Coding Agents in Simulation and the Real World},
  author={Gao, Hongcheng and Zeng, Jianshu and Zhou, Alex and Ge, Shijia and Zheng, Zelin and Shangguan, Xuan and Wang, Yazhe and Zhu, Jay and Wan, Yexing and Li, Xiping and others},
  journal={arXiv preprint arXiv:2610.23479},
  year={2026}
}

@article{fastrua,
  title={Fast-RUA: Post-Training a Real-Time Robot-Use Agent},
  author={Guo, Yanjiang and Yan, Haodong and Zhong, Zhide and Ban, Tun and Ji, Xiang and Liu, Chenxin and Liu, Yichen and Lu, Qingzhou and Ma, Yibo and Shi, Chengming and others},
  journal={arXiv preprint arXiv:2612.06021},
  year={2026}
}

@inproceedings{aha,
  title={AHA: A Vision-Language-Model for Detecting and Reasoning Over Failures in Robotic Manipulation},
  author={Duan, Jiafei and Pumacay, Wilbert and Kumar, Nishanth and Wang, Yi Ru and Tian, Shulin and Yuan, Wentao and Krishna, Ranjay and Fox, Dieter and Mandlekar, Ajay and Guo, Yijie},
  booktitle={International Conference on Learning Representations (ICLR)},
  year={2025}
}

@article{active_perception,
  title={Revisiting Active Perception},
  author={Bajcsy, Ruzena and Aloimonos, Yiannis and Tsotsos, John K.},
  journal={Autonomous Robots},
  volume={42},
  number={2},
  pages={177--196},
  year={2018}
}

@article{recova,
  title={Recova: Agent-Guided Failure Recovery for Autonomous Robotic Manipulation},
  author={Liu, Isabella and Cheng, An-Chieh and Bjorck, Johan and Yu, Zhiding and Yin, Hongxu and Kautz, Jan and Fan, Linxi and Zhu, Yuke and Liu, Sifei},
  journal={arXiv preprint arXiv:2610.01178},
  year={2026}
}

@inproceedings{reflexion,
  title={Reflexion: Language Agents with Verbal Reinforcement Learning},
  author={Shinn, Noah and Cassano, Federico and Gopinath, Ashwin and Narasimhan, Karthik and Yao, Shunyu},
  booktitle={Advances in Neural Information Processing Systems (NeurIPS)},
  volume={36},
  pages={8634--8652},
  year={2023}
}

@inproceedings{reflect,
  title={REFLECT: Summarizing Robot Experiences for Failure Explanation and Correction},
  author={Liu, Zeyi and Bahety, Arpit and Song, Shuran},
  booktitle={Proceedings of the 7th Conference on Robot Learning (CoRL)},
  volume={229},
  pages={3468--3484},
  year={2023}
}

@article{voyager,
  title={Voyager: An Open-Ended Embodied Agent with Large Language Models},
  author={Wang, Guanzhi and Xie, Yuqi and Jiang, Yunfan and Mandlekar, Ajay and Xiao, Chaowei and Zhu, Yuke and Fan, Linxi and Anandkumar, Anima},
  journal={Transactions on Machine Learning Research (TMLR)},
  year={2024}
}

@article{aspire,
  title={ASPIRE: Agentic /Skills Discovery for Robotics},
  author={Lu, Runyu and Wu, Yubo and Kou, Ethan and Lin, Haotian and Fu, Letian and Xiao, Wenli and Mandlekar, Ajay and Xu, Yinzhen and Shi, Guanya and Goldberg, Ken and others},
  journal={arXiv preprint arXiv:2607.00272},
  year={2026}
}

@article{rescue,
  title={RESCUE: Is This Alarm Worth Acting On? Counterfactual Evaluation of VLA Runtime Monitors},
  author={Ahmedt-Aristizabal, David and Khamis, Abdelwahed and Armin, Mohammad Ali and Petersson, Lars},
  journal={arXiv preprint arXiv:2610.13516},
  year={2026}
}

\end{document}